\pdfoutput=1

\documentclass[11pt]{article}

\usepackage[final]{acl}

\usepackage{times}
\usepackage{latexsym}

\usepackage[T1]{fontenc}

\usepackage[utf8]{inputenc}

\usepackage{microtype}

\usepackage{inconsolata}

\usepackage{graphicx}

\usepackage{amsmath,amsfonts,bm}

\def\eqref#1{equation~\ref{#1}}

\def\1{\bm{1}}

\DeclareMathAlphabet{\mathsfit}{\encodingdefault}{\sfdefault}{m}{sl}
\SetMathAlphabet{\mathsfit}{bold}{\encodingdefault}{\sfdefault}{bx}{n}

\usepackage{xurl}
\usepackage{cleveref}
\usepackage{multirow}
\usepackage{booktabs}
\usepackage{pifont}
\usepackage[framemethod=TikZ]{mdframed}
\usepackage{subcaption}
\usepackage{enumitem}
\usepackage{tikz}
\usetikzlibrary{calc, shapes.geometric, arrows.meta, positioning, fit, backgrounds}

\title{IndicSwipe-v2: A High-Performance, On-Device Gesture Typing Mobile Keyboard for 22 Indian Languages}

\author{
  $^*$Srihari Sriramula\textsuperscript{1}, \thanks{Equal Contribution.}Thanmay Jayakumar\textsuperscript{1,2},
  Raj Dabre\textsuperscript{1,2} \\
  \\
  \textsuperscript{1}Nilekani Centre at AI4Bharat,
  \textsuperscript{2}Indian Institute of Technology Madras, India
}

\newcommand{\fturl}[1]{\footnote{\small \url{#1}}}

\begin{document}
\maketitle
\begin{abstract}
We present \textbf{IndicSwipe-v2}, an open-source, on-device gesture keyboard for swipe-typing across all 22 scheduled languages of India. Unlike closed-source commercial keyboards such as GBoard, IndicSwipe-v2 is fully open, running two compact on-device Transformer models, one for gesture decoding over the familiar Roman QWERTY layout, and one for transliterating the result into native script, entirely offline via ONNX Runtime. The system is optimized for real-time mobile use, achieving an average inference latency of ~50ms per swipe on commodity Android hardware. We release the trained models, an expanded transliteration dataset covering languages that previously lacked resources, and a human-swiped evaluation benchmark spanning all 22 languages. We hope IndicSwipe-v2 makes native-script mobile typing accessible to underserved Indian-language speakers and lowers the barrier to further research on gesture typing for non-Latin, low-resource scripts.
\end{abstract}
\begin{figure}[t]
\centering
\includegraphics[width=\linewidth]{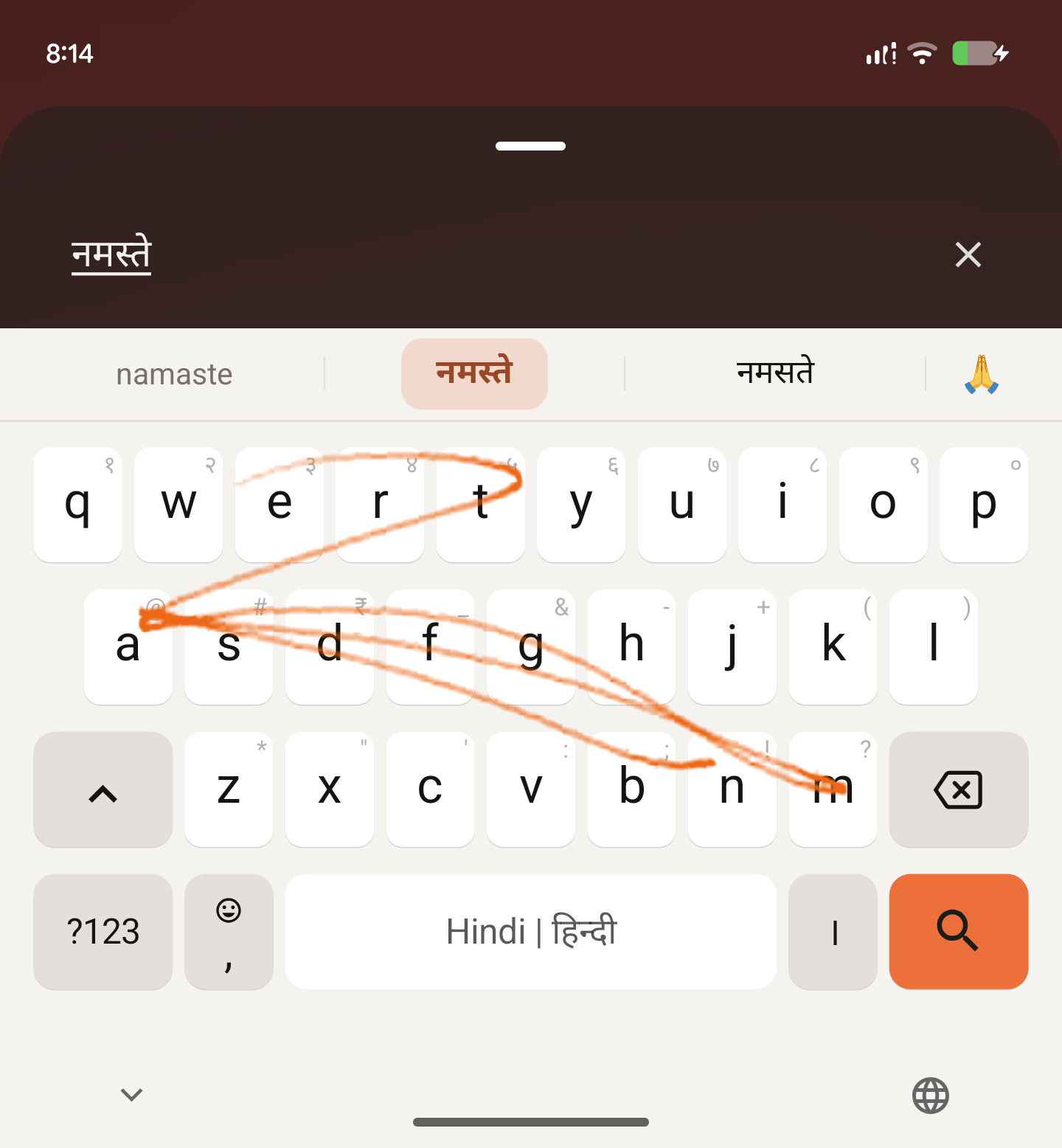}
\caption{IndicSwipe-v2 running on-device, showing a swipe gesture and its transliterated native-script output.}
\label{fig:app_screenshot}
\end{figure}

\begin{figure*}[!ht]
    \centering
    \includegraphics[width=\textwidth]{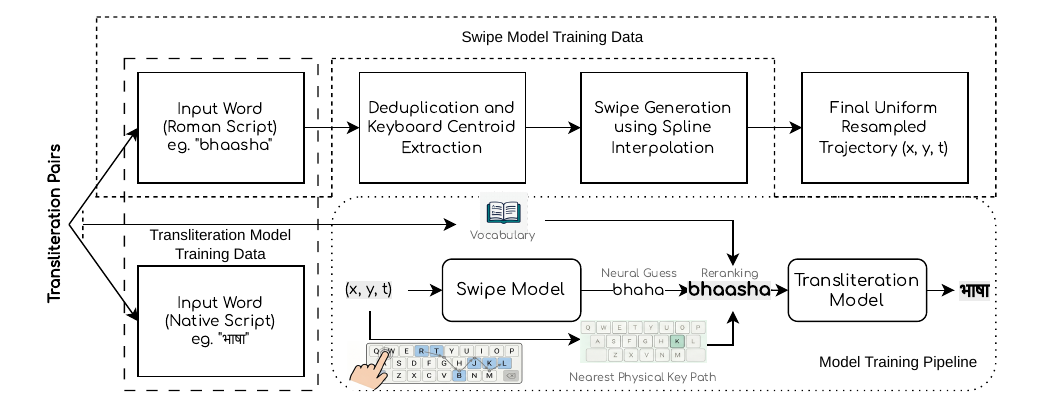}
    \caption{An overview of IndicSwipe-v2 data generation and model training pipeline.}
    \label{fig:architecture}
\end{figure*}

\section{Introduction}
Gesture typing (Swipe-to-Type) has become a standard input method on modern mobile devices, significantly increasing typing speed and user comfort. However, state-of-the-art gesture typing systems remain closed-source and often are not optimised for non-Latin script languages. We present \textbf{IndicSwipe-v2}, the first open-source, on-device gesture keyboard tailored for the unique linguistic diversity of the Indian subcontinent. IndicSwipe-v2 supports 22 constitutionally recognized languages of India in their native scripts alongside their popular romanized variants (e.g., Hinglish, Tanglish etc.).

The 22 scheduled languages of India are written across multiple, structurally distinct script families, ranging from Brahmi-derived alphasyllabaries such as Devanagari, Tamil, and Bengali, to the Perso-Arabic abjad used by Urdu and Kashmiri, to Ol Chiki, a true alphabet used by Santali. This diversity, combined with the large effective character sets of native scripts (Devanagari alone has over 45 base characters before accounting for matras and conjuncts), makes native-script swipe input difficult to scale across languages on small mobile screens. The Roman script, with only 26 letters, allows a compact, well-spaced layout far better suited to accurate trajectory decoding. Moreover, QWERTY is the universal keyboard layout on Indian smartphones, and users are highly familiar with it. 

IndicSwipe-v2 is built as a fully functional Android keyboard application, with both the gesture decoding and transliteration models exported to ONNX \cite{onnxruntime} and run entirely on-device via ONNX Runtime, requiring no network connectivity. To make real-time swipe decoding practical on commodity hardware, we apply FP16 half-precision quantization, leveraging ARMv8.2 with native FP16 extensions available on mobile devices to achieve a 9$\times$ speedup over FP32 inference, reducing per-swipe latency from approximately 437ms to 51ms. 

We pin inference to CPU execution with 4-thread parallelism via ONNX Runtime, which we found empirically fastest on-device. During inference, the app uses greedy decoding in place of the vectorized beam search used during offline evaluation, trading a small amount of accuracy for significantly lower per-character generation latency. Models and vocabulary files are loaded directly from the app's bundled assets to minimize initialization time. Alongside the application, we release our training pipeline, datasets, and a human-swiped evaluation benchmark spanning all 22 languages. 

The Android application is available for download on the Google Play Store \footnote{\url{https://play.google.com/store/apps/details?id=com.indicswipe.ai4bharat}} and Apple App Store\footnote{\url{https://apps.apple.com/us/app/indicswipe/id6827900351}}. The model training pipeline, datasets, and ONNX exports are all fully open-sourced on GitHub \footnote{\url{https://github.com/AI4Bharat/Indic-Swipe-v2/}}, and a video demonstration can be found on YouTube \footnote{\url{https://youtu.be/PkR4CQ0rF88}}. We hope IndicSwipe-v2 encourages further work on efficient, on-device gesture typing for low-resource and non-Latin scripts.

\section{Related Work}
\subsection{Gesture Swiping}
Gesture typing has been extensively studied for Latin-script keyboards, and commercial systems like Google's GBoard now support swipe input across all 22 scheduled Indian languages. GBoard remains entirely closed-source, with decoding architecture, training data, and true Indic-language quality undocumented and inaccessible to researchers, though foundational work combines recurrent neural decoders with finite-state transducer decoding for gesture typing \citep{7178336}. Existing open-source Indian-language keyboards, such as Indic Keyboard \citep{indickeyboard}, largely support only tap-based typing, leaving swipe either unimplemented or reliant on proprietary binaries. Recent efforts such as CleverKeys \citep{CleverKeys_Development_Team_CleverKeys_Privacy-First_Neural_2025} release fully on-device neural swipe keyboards but remain Latin-script only. \citet{biju-etal-2020-joint} introduced neural architectures for gesture decoding across 7 languages, demonstrating feasibility, but remained a research exploration with no deployable keyboard released.

\subsection{Transliteration Systems}
Transliteration, mapping romanized text to its native-script equivalent, is a well-studied NLP problem central to any Roman-script Indic input method. Early approaches relied on rule-based and finite-state transducer methods \citep{malik-etal-2008-hindi, hellsten-etal-2017-transliterated}, while later work adopted statistical and sequence-to-sequence neural models to better capture the ambiguous, many-to-many mappings between Roman spellings and native orthography \citep{rosca-breuel-2016-sequence}. More recently, large-scale multilingual systems such as IndicXlit \citep{madhani-etal-2023-aksharantar} have substantially improved accuracy and coverage by training across multiple Indic scripts simultaneously. However, IndicXlit supports only 20 of the 22 scheduled languages and, like most prior systems, assumes a single canonical script per language, whereas languages such as Sindhi are written in multiple co-official scripts (Devanagari and Perso-Arabic) depending on region and community.

\section{IndicSwipe-v2}
\begin{figure}[t]
\centering
\resizebox{\columnwidth}{!}{%
\begin{tikzpicture}[
    node distance=6mm and 5mm,
    box/.style={draw, rounded corners=3pt, minimum width=26mm, minimum height=10mm,
                align=center, font=\footnotesize, fill=white, inner sep=2pt},
    small/.style={font=\scriptsize},
    arrow/.style={-{Stealth[length=1.8mm]}, thick}
]

\node[box] (raw) {Raw swipe\\$(x, y, t)$ samples};
\node[box, right=of raw] (kb) {QWERTY layout\\key coordinates};

\node[box, below=of raw] (feat) {6D trajectory\\features};
\node[box, below=of kb] (nk) {Nearest-key\\embedding};

\node[box, below=8mm of $(feat)!0.5!(nk)$, minimum width=40mm] (concat) {Concatenate + sinusoidal\\positional encoding};

\node[box, below=of concat, fill=blue!5] (enc) {Transformer encoder\\6 layers, 8 heads, dim 256};

\node[box, below=of enc, fill=orange!5] (dec) {Transformer decoder\\4 layers, cross-attention};

\node[box, below=of dec] (out) {Output character\\probabilities};


\draw[arrow] (raw) -- (feat);
\draw[arrow] (kb) -- (nk);
\draw[arrow] (feat.south) -- ++(0,-3mm) -| (concat.north);
\draw[arrow] (nk.south) -- ++(0,-3mm) -| (concat.north);
\draw[arrow] (concat) -- (enc);
\draw[arrow] (enc) -- (dec);
\draw[arrow] (dec) -- (out);

\begin{scope}[on background layer]
\node[draw, dashed, inner sep=4mm, fit=(raw)(kb)(feat)(nk)(concat)(enc)(dec)(out),
      label={[font=\small]above:Swipe Model Decoding}] {};
\end{scope}

\end{tikzpicture}%
}
\caption{Low-level diagram of the swipe gesture decoding model.}
\label{fig:lld_swipe_model}
\end{figure}
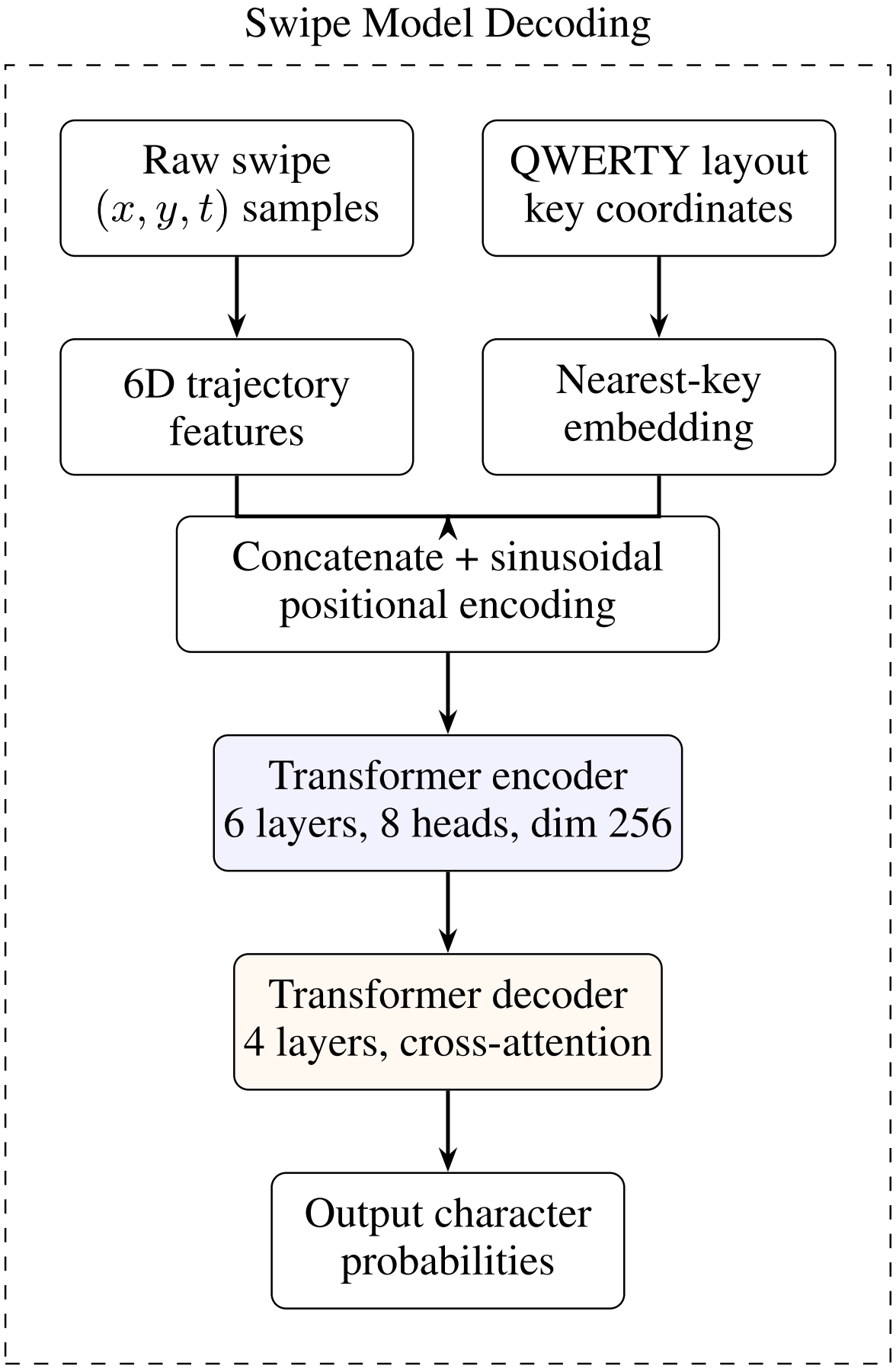

We describe the design of IndicSwipe-v2, covering how training data is constructed, how the on-device models are built, and how they are optimized for real-time mobile deployment. A high-level system overview is presented in Figure \ref{fig:architecture} and a low-level infererce overview in Figure \ref{fig:lld_swipe_model}.

\subsection{Dataset Creation}
\label{sec:dataset_creation}
We build our transliteration dataset from Aksharantar \citep{madhani-etal-2023-aksharantar}, supplemented with synthetic pairs generated from IndicVoices \citep{javed-etal-2024-indicvoices} vocabulary and Gemini 2.5 Pro \citep{gemini-2.5} synthetic romanizations, together covering all 22 scheduled languages (Appendix~\ref{app:dataset_stats}). For gesture training, we synthetically generate swipe trajectories for each romanized word by connecting QWERTY key coordinates with jittered Catmull-Rom spline interpolation \cite{catmull1974class}, uniformly resampled into $(x, y, t)$ sequences used to train the gesture decoder to reconstruct the word.



\subsection{Model Architecture}
IndicSwipe-v2 consists of two components trained separately: a gesture decoding model that converts swipe trajectories into romanized text, and a transliteration model that converts romanized text into native script. Both are intentionally kept lightweight to support on-device inference.

\subsubsection{Swipe Model}
\paragraph{Feature Extraction} Before being passed to the model, the raw swipe trajectory, consisting of $(x, y, t)$ samples, is expanded into a 6-dimensional feature vector at every point: normalized $x$ and $y$ coordinates, velocity ($v_x$, $v_y$), and acceleration ($a_x$, $a_y$). We additionally compute the geometrically nearest QWERTY key to each point along the trajectory, which is embedded and concatenated with the trajectory features.

\paragraph{Encoder} We use a 6-layer Transformer encoder with 8 attention heads and a hidden dimension of 256. The concatenated trajectory and nearest-key embeddings are projected into this hidden space, combined with sinusoidal positional encodings to preserve temporal order, and processed by the encoder to produce a contextual representation of the entire swipe gesture.

\paragraph{Decoder} A 4-layer Transformer decoder (8 attention heads) autoregressively generates the output character sequence. During training, we use teacher forcing: the ground-truth romanized word is shifted right by one position and fed to the decoder alongside a causal mask. The decoder cross-attends to the encoder's output at each step to align spatial regions of the swipe with output characters, producing a probability distribution over the character vocabulary at every position.

\subsubsection{Transliteration Model}
For transliterating decoded romanized text into native script, we adopt the same Transformer-based architecture as IndicXlit, finetuned on the combined dataset described in Section~\ref{sec:dataset_creation}.

\subsection{On-Device Deployment}
\label{sec:on_device_deployment}
IndicSwipe-v2 is deployed as a fully functional Android keyboard application (Figure~\ref{fig:app_screenshot}), implemented natively in Kotlin to allow direct integration with Android's \texttt{InputMethodService} framework and low-level control over input handling required for real-time gesture decoding. Both the gesture decoding and transliteration models are exported to ONNX and run entirely on-device via ONNX Runtime, requiring no network connectivity or server-side inference.

\paragraph{Quantization} We apply FP16 half-precision quantization to both models, with ARMv8.2-A native FP16 extensions available on modern mobile chipsets. On a Pixel 7 Pro, this yields a 9$\times$ speedup over standard FP32 inference.

\paragraph{Execution Backend} We explicitly avoid Android's Neural Networks API (NNAPI) for hardware acceleration. In our experiments, NNAPI degraded performance substantially, with latency increasing to approximately 800ms, due to unsupported operators and layout conversion overhead when falling back to CPU execution mid-graph. Instead, we pin inference strictly to CPU execution, configured with 4-thread parallelism via ONNX Runtime's session options, which we found to be the fastest across devices.

\paragraph{Decoding Strategy} During training and offline evaluation, we use vectorized beam search to maximize accuracy. For production deployment, however, the app uses greedy decoding (beam width of 1, selecting the argmax logit at each autoregressive step), substantially reducing per-character generation overhead at a small cost to accuracy, a trade-off we find favorable for real-time interactive typing.

\paragraph{Asset Loading} The application loads ONNX models and vocabulary files directly from the APK's bundled assets directory at startup, bypassing fallback checks against internal storage, which reduces keyboard initialization latency.

\paragraph{Speed Invariance} To ensure a smooth typing experience for users swiping at different speeds, the application dynamically resamples all incoming gesture trajectories to a fixed sequence length of 150 points before inference. This guarantees a constant computational load regardless of whether the user swipes rapidly or slowly, so that on-device latency for a given word remains stable, averaging approximately 50ms overall (Table~\ref{tab:main_results}) across different speeds.


\section{Benchmark and Performance}

\subsection{Human-Swiped Evaluation Benchmark}
To evaluate IndicSwipe-v2, we construct and open-source a human-swiped benchmark spanning all 22 scheduled languages of India. For each language, we collect 100 words, each swiped by human annotators at three distinct speeds, slow, medium, and fast, to capture varying levels of gesture difficulty and trajectory noise. Since the output of our gesture decoding model is romanized text, all collected swipes are recorded and evaluated in the Roman script. Each of the 100 words per language, along with its corresponding native-script equivalent, is manually verified by native speakers of that language to ensure correctness. In total, the benchmark comprises 22$\times$100$\times$3 $=$ 6600 human-swiped gestures across 22 languages, and we release it publicly to support future work on gesture typing for Indic scripts.

Table~\ref{tab:main_results} reports overall word-level accuracy and on-device latency for the 22 Indic languages \footnote{We could not compare with existing keyboards as they are either fully closed-source, or they are open-source but do not have a working app, or are not trained on Indic languages.}.


\begin{table}[h]
\centering
\small
\begin{tabular}{lccc}
\toprule
\textbf{Language} & \textbf{Accuracy (\%)} & \textbf{CER (\%)} & \textbf{Latency
 (ms)} \\
\midrule
Assamese   & 86.2 & 8.9 & 27.1 \\
Bengali    & 85.7 & 8.4 & 43.3 \\
Bodo       & 97.3 & 3.3 & 48.9 \\
Dogri      & 77.5 & 13.8 & 40.2 \\
Gujarati   & 86.0 & 13.3 & 24.4 \\
Hindi      & 90.9 & 6.1 & 54.7 \\
Kannada    & 79.7 & 13.3 & 54.0 \\
Kashmiri   & 83.9 & 13.6 & 44.3 \\
Konkani    & 74.0 & 15.7 & 45.5 \\
Maithili   & 75.4 & 15.2 & 55.9 \\
Malayalam  & 77.7 & 14.7 & 40.9 \\
Manipuri   & 87.0 & 7.7 & 50.5 \\
Marathi    & 85.7 & 8.8 & 49.0 \\
Nepali     & 84.0 & 10.7 & 55.2 \\
Odia       & 82.5 & 7.6 & 60.6 \\
Punjabi    & 83.3 & 8.5 & 47.3 \\
Sanskrit   & 85.3 & 11.8 & 44.1 \\
Santali    & 92.7 & 5.4 & 50.4 \\
Sindhi     & 75.0 & 12.0 & 50.4 \\
Tamil      & 77.7 & 12.6 & 119.6 \\
Telugu     & 82.6 & 11.5 & 90.6 \\
Urdu       & 86.4 & 9.4 & 41.8 \\
\bottomrule
\end{tabular}
\caption{Benchmark Results (Top-3, Overall Average Speed). Though the deployed keyboard outputs the Top-1 word, we display the Top-3 candidates to the user.}
\label{tab:main_results}
\end{table}


\subsection{User Feedback}
To evaluate real-world usability, we first conducted a pilot study with a small group of early users. Quantitative feedback indicates strong overall reception, with the keyboard receiving an average satisfaction rating of 7.50 out of 10. When switching between English and Indic languages, 62.5\% of users found the experience ``Very Easy and seamless.'' The primary native-script swipe typing feature received an average quality rating of 3.25 out of 5, and transliteration speed and correctness satisfied 75\% of participants. Prediction, auto-correction, and contextual suggestion accuracy were predominantly rated as Fair or Good. Consequently, 100\% of participants stated they would recommend the application to others. Subjective feedback was limited but highly constructive; users praised the multi-language switching capabilities while requesting voice typing integration, improved word suggestions, and better handling of context-specific transliteration ambiguities (e.g., specific Nepali vowel sequences).


\section{Conclusion}
We present IndicSwipe-v2, the first open-source, on-device gesture keyboard supporting all 22 scheduled languages of India in their native scripts. By performing gesture recognition over the familiar Roman QWERTY layout and coupling it with a transliteration model trained on an expanded dataset, including languages such as Dogri and Santali that lack prior transliteration resources, we bridge a gap left open by closed-source proprietary keyboards and prior research efforts that were never deployed as usable applications. We further release a human-swiped evaluation benchmark spanning all 22 languages to support reproducible research in this space. Our results show that a compact, on-device Transformer architecture can achieve competitive accuracy while remaining practical for real-world mobile deployment. We hope IndicSwipe-v2 lowers the barrier to native-script typing for the hundreds of millions of Indian-language speakers currently underserved by existing input methods, and encourages further open research on gesture typing for non-Latin, low-resource scripts.

\bibliography{custom}

\appendix

\section{Dataset Statistics}
\label{app:dataset_stats}
We build our transliteration dataset from Aksharantar \citep{madhani-etal-2023-aksharantar}, the largest publicly available corpus of Roman-native transliteration pairs for Indian languages. To supplement this, particularly for languages and scripts with limited coverage, we generate additional synthetic transliteration pairs by extracting native-script vocabulary from IndicVoices \citep{javed-etal-2024-indicvoices}, chosen for its conversational register that closely resembles the kind of language people actually type on mobile devices, and prompting Gemini 2.5 Pro \citep{gemini-2.5} to generate corresponding romanized variants. Table~\ref{tab:language_dataset_stats} reports the number of word pairs sourced from each dataset for all 22 scheduled languages. We use the resulting combined vocabulary not only for training our transliteration model but also as the reference lexicon for post-processing and decoding.

\begin{table}[h] \centering \small \begin{tabular}{lrrr} \toprule \textbf{Language} & \textbf{Aksharantar} & \textbf{IndicVoices} & \textbf{Total} \\ \midrule Assamese & 187,924 & 34,201 & 222,125 \\ Bengali & 1,256,871 & 56,593 & 1,313,464 \\ Bodo & 42,767 & 66,901 & 109,668 \\ Dogri & 5,584 & 57,069 & 62,653 \\ Gujarati & 1,173,708 & 5,421 & 1,179,129 \\ Hindi & 1,315,624 & 41,386 & 1,357,010 \\ Kannada & 2,925,133 & 87,633 & 3,012,766 \\ Kashmiri & 57,999 & 76,794 & 134,793 \\ Konkani & 621,069 & 101,610 & 722,679 \\ Maithili & 291,878 & 75,690 & 367,568 \\ Malayalam & 4,120,685 & 94,811 & 4,215,496 \\ Manipuri & 18,209 & 88,483 & 106,692 \\ Marathi & 1,472,584 & 62,440 & 1,535,024 \\ Nepali & 2,404,319 & 58,497 & 2,462,816 \\ Odia & 353,813 & 80,657 & 434,470 \\ Punjabi & 534,841 & 37,542 & 572,383 \\ Sanskrit & 1,822,069 & 85,408 & 1,907,477 \\ Santali & 0 & 73,469 & 73,469 \\ Sindhi & 74,497 & 68,450 & 142,947 \\ Tamil & 3,251,225 & 147,710 & 3,398,935 \\ Telugu & 2,447,503 & 76,532 & 2,524,035 \\ Urdu & 726,321 & 19,549 & 745,870 \\ \midrule \textbf{Total} & \textbf{25,086,414} & \textbf{1,334,894} & \textbf{26,421,308} \\ \bottomrule \end{tabular} \caption{Language-wise contribution of Aksharantar and IndicVoices transliteration word pairs used in IndicSwipe-v2.} \label{tab:language_dataset_stats} \end{table}

\section{Synthetic Swipe Generation}
\label{app:swipe_generation}
Given a romanized word, we synthetically generate the corresponding swipe gesture used to train the gesture decoder. We first map each character in the word to its $(x, y)$ coordinate on a standard QWERTY keyboard layout, and connect the resulting sequence of key coordinates using Catmull-Rom spline interpolation to obtain a smooth, continuous trajectory. To simulate the imprecision of real human swipes, we add controlled jitter to the interpolated path. The final trajectory is uniformly resampled into a sequence of $(x, y, t)$ points, which serves as the input to our gesture decoding model, trained to reconstruct the original romanized word as output.

\section{Comparison with IndicXlit}
\label{app:indicxlit}
\begin{figure}[!h]
    \centering
    \includegraphics[width=\linewidth]{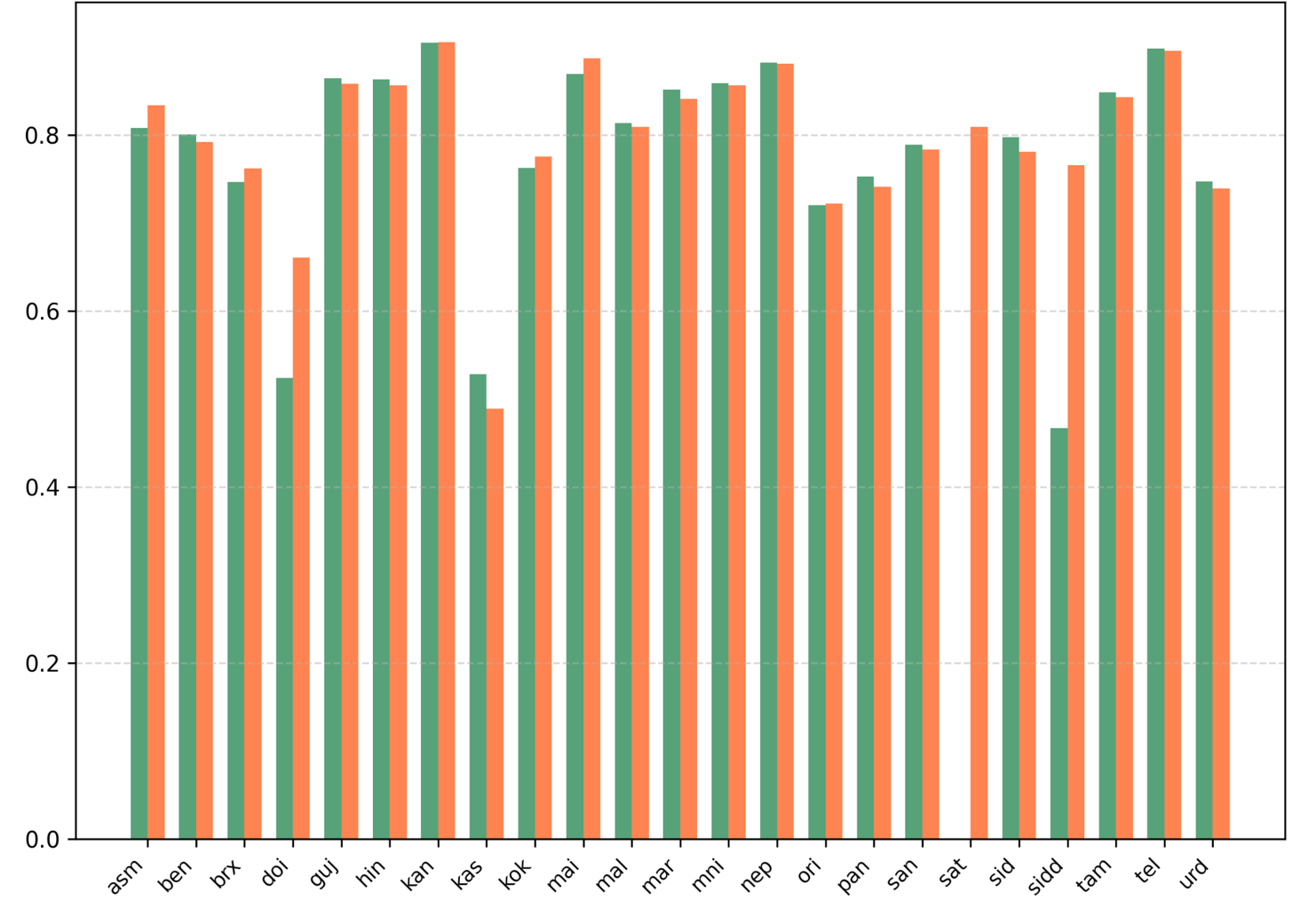}
    \caption{Transliteration accuracy compared between IndicXlit and IndicSwipe-v2, showing that our model performs competitively on shared languages while additionally extending coverage to Dogri and Santali (IndicXlit evaluates Dogri on a zero-shot setup via Hindi, but no Dogri training data existed before).}
    \label{fig:transliteration_resuts}
\end{figure}

Since our transliteration model shares the same benchmark and evaluation setup as IndicXlit \citep{madhani-etal-2023-aksharantar}, we compare transliteration performance directly against it. As IndicXlit supports only 20 of the 22 scheduled languages, we evaluate on the overlapping set for a fair comparison, and separately report results on Dogri and Santali, for which no transliteration training data existed in IndicXlit. Figure~\ref{fig:transliteration_resuts} presents this comparison.

\begin{figure*}[t]
\centering
\includegraphics[width=\linewidth]{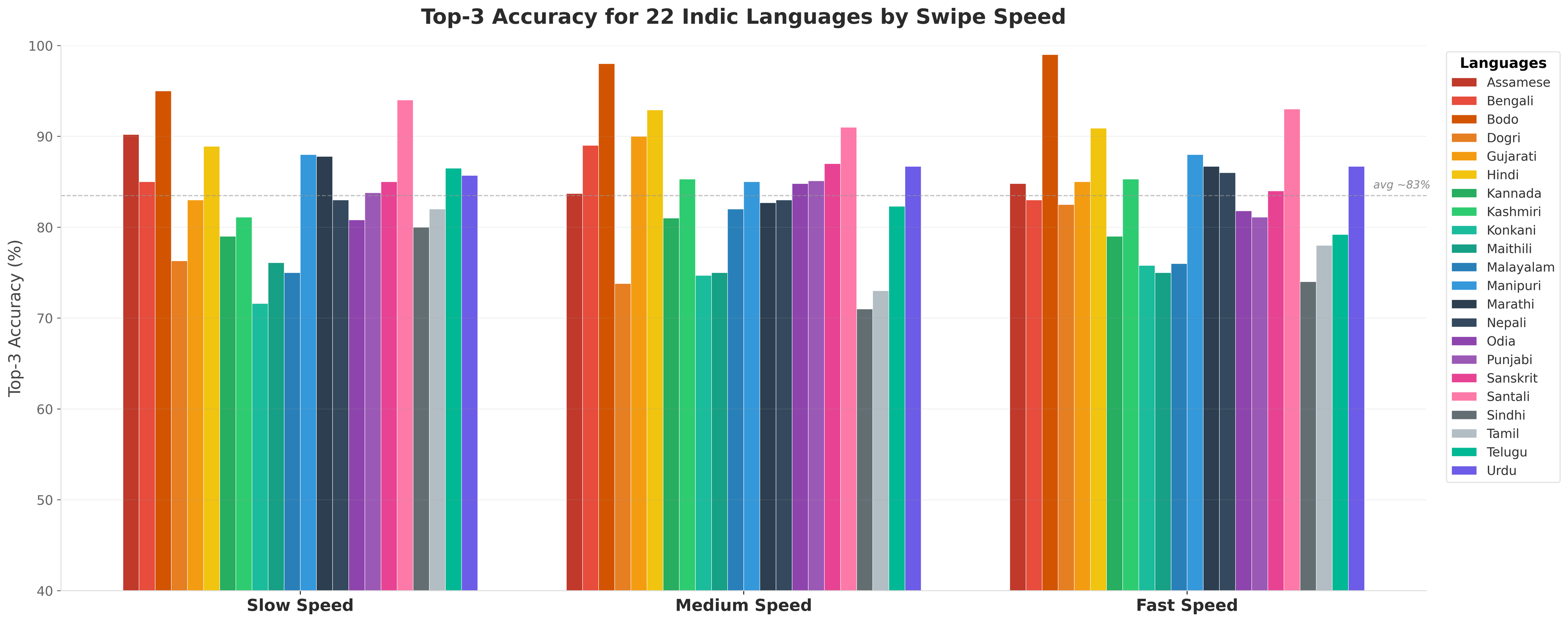}
\caption{Top-3 accuracy for all 22 languages across slow, medium, and fast swipe speeds. The dashed line indicates the overall average (~83\%). Y-axis truncated at 40\% for readability.}
\label{fig:speed_analysis}
\end{figure*}

\section{Speed-Accuracy Analysis}
\label{app:speed_analysis}
Figure~\ref{fig:speed_analysis} reports Top-3 accuracy across all 22 languages, broken down by swipe speed (slow, medium, fast). Accuracy remains stable across speeds for most languages, with an overall average of approximately 83\% Top-3 accuracy regardless of swipe speed.

\end{document}